%% file: root.tex
\documentclass[letterpaper, 10 pt, conference]{ieeeconf}

\usepackage{multirow} 
\usepackage{graphicx} 
\usepackage[table,xcdraw]{xcolor}
\usepackage{cite}
\usepackage{amsmath}
\usepackage{amssymb}
\usepackage{adjustbox}

\IEEEoverridecommandlockouts
\title{\LARGE \bf SIFT-VLA: Attention-Map-Free Relevance–Diversity Pruning for FlashAttention-Compatible Vision-Language-Action Inference}

\author{Woo-Jin Wang$^{\ast1,2}$,
        Eun-Sol Park$^{\ast1,2}$,
        Seong-Jun Kim$^{1,2}$,
        Su-Min Kim$^{1}$,
        and Yong-Goo Shin$^{\dagger1,2}$%
\thanks{$\ast$ Woo-Jin Wang and Eun-Sol Park contributed equally
to this work.}%
\thanks{$\dagger$ Corresponding author: Yong-Goo Shin
(e-mail: ygshin92@korea.ac.kr).}%
\thanks{$^{1}$Department of Electronics and Information Engineering,
Korea University, Sejong 30019, Republic of Korea.}%
\thanks{$^{2}$Division of Smart Energy Convergence Engineering,
Korea University, Sejong 30019, Republic of Korea.}%
}

\usepackage{amsmath,amssymb}                                        
\usepackage{algorithm}                                              
\usepackage{algpseudocode}
    
\begin{document}
\bstctlcite{IEEEexample:BSTcontrol}

\maketitle
\thispagestyle{empty}
\pagestyle{empty}

\input{0_abstract}
\input{1_introduction}
\input{2_related}
\input{3_method}

\input{4_experiment}
\input{5_conclusion}

\input{appendix}
\bibliographystyle{IEEEtran}
\bibliography{references}

\end{document}

%% file: 0_abstract.tex
\begin{abstract}
Vision-language-action (VLA) models incur substantial inference cost from repeatedly processing dense visual-token sequences during closed-loop control. Visual-token pruning reduces this burden by removing redundant tokens before subsequent processing, yet many task-aware methods rely on explicit attention maps to determine which tokens should be retained. Accessing these maps can require their materialization during inference, limiting compatibility with implementations such as FlashAttention. This tension motivates task-aware token selection that does not depend on explicit attention-map extraction. To this end, we propose SIFT-VLA, a training-free visual-token pruning framework that operates directly on hidden representations. SIFT-VLA measures instruction relevance through visual--language hidden-state similarity and complements it with subset-dependent feature diversity to preserve task-relevant and complementary visual evidence. Their relative influence is adjusted according to the current selection state, avoiding a manually tuned relevance--diversity trade-off. This attention-map-free method preserves compatibility with FlashAttention execution. Experiments across multiple VLA architectures and simulation benchmarks demonstrate that SIFT-VLA maintains strong manipulation performance under aggressive token reduction and outperforms competing pruning methods. Latency measurements accounting for Transformer computation, token-pruning overhead, and generation-loop overhead further demonstrate that combining SIFT-VLA with FlashAttention yields additional inference speedups. Code is available at https://github.com/KU-AIVS/SIFT-VLA.
\end{abstract}

%% file: 1_introduction.tex
\section{Introduction}

Recent vision-language-action (VLA) models~\cite{brohan2022rt,brohan2023rt,black2024pi_0,kim2024openvla,kim2025fine,intelligence2025pi05,zhao2025cot,li2024cogact} have demonstrated remarkable capabilities in robotic manipulation by integrating visual perception, language understanding, and action generation in a unified framework. Such capabilities, however, come at substantial inference cost. In closed-loop control, dense visual-token sequences must be repeatedly propagated through the model for every action prediction, making visual processing a significant source of latency. This cost grows further in multi-view VLA systems~\cite{kim2025fine,intelligence2025pi05}, where visual tokens from multiple cameras are processed jointly. Reducing redundant visual computation while preserving the information required for action generation is therefore an important step toward efficient VLA inference.

Visual-token pruning addresses this bottleneck by restricting subsequent computation to a compact subset of visual tokens~\cite{chen2024image,zhang2024sparsevlm,wang2025specprune}. Some approaches exploit redundancy in visual representations, retaining diverse tokens while discarding those with similar features~\cite{alvar2025divprune,zhang2025vispruner}. Although such selection can preserve broad visual coverage, selection based solely on visual cues does not account for the language instruction~\cite{zhang2025cdpruner}. In robotic manipulation, however, the utility of a visual token is strongly task dependent: a visually distinctive region may be irrelevant to the commanded action, whereas a less distinctive token may contain critical evidence about the target object, gripper, or their spatial relationship. Effective VLA pruning must therefore go beyond redundancy reduction and preserve visual evidence that is both informative and relevant to the current instruction.

To preserve such instruction-relevant evidence, conventional task-aware pruning methods estimate visual-token importance from attention patterns that capture interactions between visual representations and language or action-related signals~\cite{yang2026efficientvla,liu2025vla}. While these attention-guided scores provide an effective measure of task relevance, their use requires explicit access to attention maps during inference. This requirement is at odds with memory-efficient attention implementations such as FlashAttention, whose efficiency stems in part from avoiding the materialization of full attention matrices. Consequently, attention-based pruning may require additional attention-map computation or a fallback to standard attention at the layers used for token selection, partially offsetting the computational savings obtained from pruning itself. This tension motivates a different form of task-aware token selection that can identify instruction-relevant visual evidence without relying on explicit attention maps.

To address this limitation, we propose SIFT-VLA, a training-free visual-token pruning framework that performs task-aware selection without explicit attention maps. Rather than deriving token importance from attention weights, SIFT-VLA estimates instruction relevance directly from the similarity between visual and language hidden representations. However, relevance alone can concentrate the retained subset on visually similar task-related content, leaving complementary visual information underrepresented. SIFT-VLA therefore combines instruction relevance with subset-dependent feature diversity and adjusts their relative influence as the retained subset evolves, rather than imposing a fixed trade-off throughout token selection. By operating entirely on hidden representations, this relevance--diversity selection preserves task-aligned evidence together with complementary visual context without explicit attention-map extraction. This method allows token pruning to operate while retaining FlashAttention execution, enabling the computational benefits of both mechanisms to be realized within the same VLA inference pipeline for robotic manipulation.

We evaluate SIFT-VLA across multiple VLA architectures, token-retention ratios, and manipulation benchmarks, including OpenVLA and $\pi_{0.5}$ on LIBERO and CogACT on SIMPLER. Across these settings, SIFT-VLA consistently preserves strong task performance under aggressive visual-token reduction, outperforming existing pruning baselines in overall manipulation success. More importantly, because its token-selection process does not require explicit attention-map extraction, SIFT-VLA can retain FlashAttention execution throughout the VLA backbone. LLM latency measurements, including token-selection overhead, show that this compatibility provides additional acceleration beyond visual-token reduction alone. Consequently, these results demonstrate that task-aware visual pruning and efficient attention execution can be combined without sacrificing manipulation performance.

Our contributions are summarized as follows:
\begin{itemize}
    \item We propose SIFT-VLA, a training-free framework for task-aware visual-token pruning without explicit attention maps. This attention-map-free method enables visual-token pruning while retaining FlashAttention execution for efficient VLA inference.

    \item We introduce a hidden-state relevance--diversity selection strategy that estimates instruction relevance directly from visual--language representations and complements it with subset-dependent feature diversity. This method preserves both task-relevant evidence and complementary visual context under aggressive token reduction.

    \item We validate SIFT-VLA across multiple VLA architectures and simulation benchmarks. SIFT-VLA achieves state-of-the-art manipulation performance among competing pruning methods while delivering substantial end-to-end inference acceleration through the joint use of token pruning and FlashAttention.
\end{itemize}

%% file: 2_related.tex
\section{Related Work}

\subsection{Token-Efficient Vision-Language Model Inference}

Visual-token pruning reduces the inference cost of vision-language models (VLMs) by limiting the number of visual tokens propagated through subsequent model layers. Existing methods have explored different criteria for determining which tokens should be retained. DivPrune~\cite{alvar2025divprune}, for example, prioritizes representational diversity by greedily selecting tokens that remain distant from the retained subset in feature space. In contrast, task-aware approaches exploit attention signals to estimate cross-modal relevance. FastV~\cite{chen2024image} identifies low-importance visual tokens from intermediate-layer attention, while SparseVLM~\cite{zhang2024sparsevlm} uses language-to-vision attention to retain tokens aligned with the textual context. Although these attention-guided criteria provide a direct signal for task-aware selection, they require explicit access to attention maps or scores during inference.

This dependence has motivated attention-map-free alternatives. TopV~\cite{yang2025topv} avoids attention-score extraction and explicitly targets compatibility with FlashAttention and KV caching. IDPruner~\cite{tan2026idpruner} combines token importance with semantic diversity through maximal marginal relevance without requiring attention maps, while ReDiPrune~\cite{yu2026rediprune} jointly considers text-conditioned relevance and max--min diversity in pre-projection visual features. Collectively, these studies show that informative and non-redundant visual subsets can be constructed without materializing attention maps. However, this line of research has largely been developed for VLM and MLLM rather than closed-loop robotic control. Extending the same principle to VLA requires additional consideration, as the retained visual representations directly condition action generation throughout closed-loop control.

\subsection{Efficient Visual-Token Processing for VLA Inference}

The direct coupling between visual representations and action generation has motivated pruning strategies tailored specifically to VLA inference. VLA-Pruner~\cite{liu2025vla}, for example, combines semantic relevance from vision--language prefilling with temporally smoothed action relevance to preserve visual evidence needed for both task understanding and action execution. EfficientVLA~\cite{yang2026efficientvla} similarly constructs a task-aware and diverse visual subset, using cross-attention to identify task-relevant tokens before promoting feature diversity. Other approaches further exploit temporal information: SpecPrune-VLA~\cite{wang2025specprune} incorporates historical token importance, while SAFE-Pruner~\cite{ma2026safe} uses semantic attention consistency across inference stages. These methods improve VLA-specific token selection by incorporating task- or action-dependent signals, but their relevance estimation relies in part on explicit attention information.

Recent studies have explored attention-map-free pruning for VLA inference. FlashVLA~\cite{tan2025thinktwiceactonce} estimates token importance from representation contribution rather than explicit attention weights, while VLA-IAP~\cite{cheng2026vlaiap} incorporates semantic, temporal, and geometric cues for interaction-aware pruning. Although these approaches avoid explicit attention-map extraction, they either rely on generic representation importance or introduce additional temporal and spatial processing, leaving task-aware subset construction from the current hidden representations largely underexplored. To address this gap, SIFT-VLA jointly models instruction relevance and subset-dependent feature diversity directly in hidden-state space, enabling compact and complementary token selection while preserving compatibility with FlashAttention execution.

%% file: 3_method.tex
\section{Method}

\begin{figure*}[t]
    \centering
    \includegraphics[width=1\linewidth]{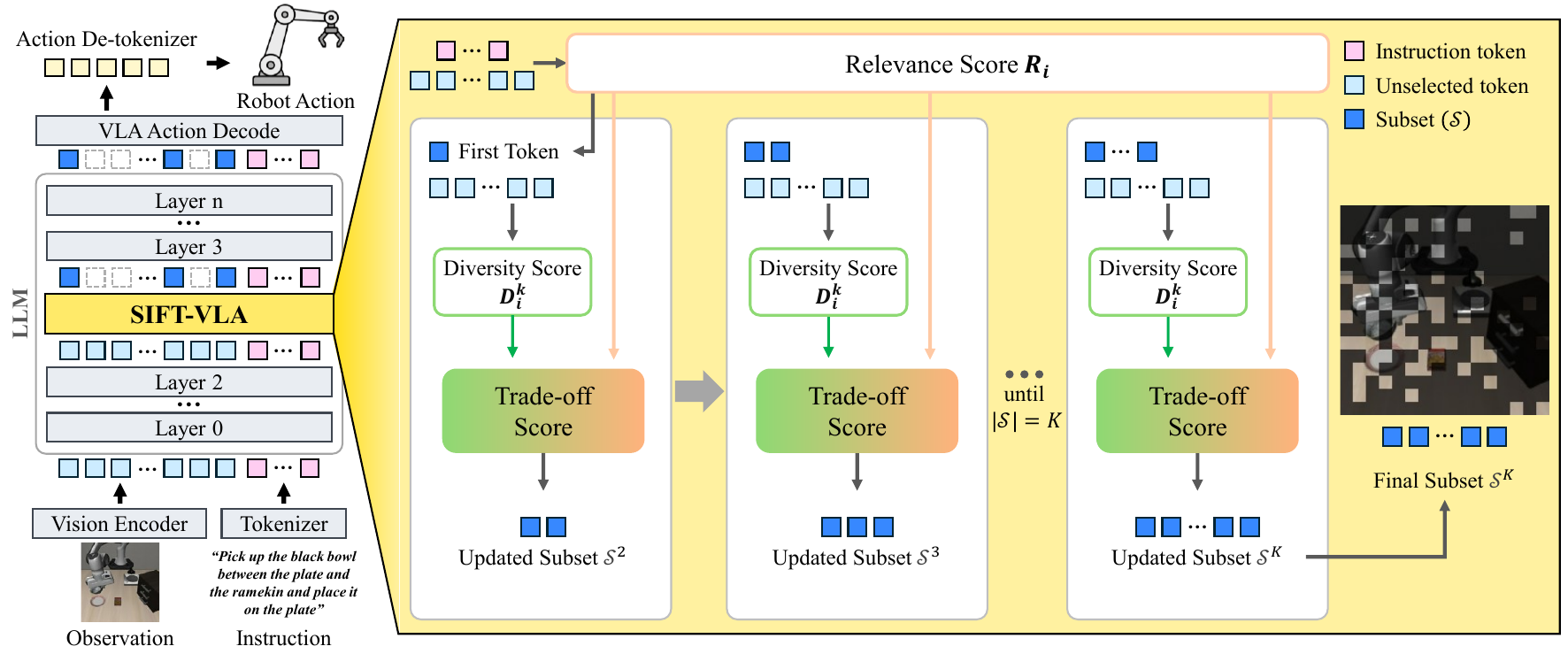}
    \caption{\textbf{Overview of SIFT-VLA.}
    SIFT-VLA computes instruction relevance and subset-dependent feature diversity directly from hidden representations. Cross-objective gaps adapt their relative influence during iterative subset construction until $K$ visual tokens are retained, without explicit attention-map extraction.}
    \label{fig:overview}
\end{figure*}

SIFT-VLA is a training-free visual-token pruning framework designed to perform task-aware selection without explicit attention-map extraction. As illustrated in Fig.~\ref{fig:overview}, SIFT-VLA operates directly on the visual and instruction hidden representations available at the pruning layer. It measures instruction relevance through visual--language similarity and evaluates subset-dependent diversity according to how much complementary information each candidate provides beyond the retained tokens. During iterative subset construction, SIFT-VLA identifies the candidates favored by relevance and diversity individually and uses their cross-objective gaps to adjust the relative influence of the two criteria at the current selection step. After each token is selected, the diversity scores and cross-objective gaps are updated with respect to the enlarged subset, and the process continues until $K$ visual tokens are retained. Because the entire selection procedure uses only hidden representations, it requires no explicit attention maps and remains compatible with FlashAttention.

\subsection{Attention-Map-Free Relevance and Diversity Scoring}
Let $\mathcal{V}=\{\mathbf{v}_i\}_{i=1}^{N}$ and
$\mathcal{T}=\{\mathbf{t}_j\}_{j=1}^{M}$ denote the visual- and instruction-token hidden states at the pruning layer, respectively, where
$\mathbf{v}_i,\mathbf{t}_j\in\mathbb{R}^{d}$.
SIFT-VLA retains $K<N$ visual tokens through iterative subset construction.
After $k$ visual tokens have been retained, $\mathcal{S}^{k}$ denotes the selected subset and
$\mathcal{U}^{k}=\mathcal{V}\setminus\mathcal{S}^{k}$ the remaining candidates.

To identify task-relevant visual evidence without explicit attention maps, SIFT-VLA measures visual--language alignment directly in the hidden-state space. We first summarize the $M$ instruction tokens into a single representation,
\begin{equation}
\mathbf{q}
=
\frac{1}{M}
\sum_{j=1}^{M}
\mathbf{t}_j.
\label{eq:instruction_pool}
\end{equation}
The relevance of each visual token is then measured by its cosine similarity to the instruction representation:
\begin{equation}
R_i
=
\mathcal{N}_{\mathcal{V}}
\left(
\frac{
\mathbf{v}_i^{\top}\mathbf{q}
}{
\|\mathbf{v}_i\|_2\|\mathbf{q}\|_2
}
\right),
\qquad i=1,\ldots,N.
\label{eq:relevance}
\end{equation}
Here, $\mathcal{N}_{\mathcal{V}}(\cdot)$ denotes min--max normalization across the $N$ visual-token scores, with a small constant $\varepsilon$ added to the max--min denominator for numerical stability. A larger $R_i$ indicates stronger alignment between the visual token and the current instruction. 

However, relevance evaluates each token independently and does not indicate whether its visual information is already represented by the retained subset. Under a limited token budget, repeatedly retaining similar visual evidence consumes capacity that could otherwise preserve complementary task-relevant information. We therefore assess each remaining candidate by how much additional visual information it provides beyond the selected tokens. A candidate should receive a high diversity score only when it is dissimilar to all tokens already retained; accordingly, we measure its diversity by the distance to its most similar retained token. 

For a nonempty subset $\mathcal{S}^{k}$, we define the diversity score of candidate $\mathbf{v}_i$ as

\begin{equation}
D_i^{k}
=
\mathcal{N}_{\mathcal{V}}
\left(
\min_{\mathbf{v}_j\in\mathcal{S}^{k}}
\left(
1-
\frac{
\mathbf{v}_i^{\top}\mathbf{v}_j
}{
\|\mathbf{v}_i\|_2\|\mathbf{v}_j\|_2
}
\right)
\right),
\qquad
\mathbf{v}_i\in\mathcal{U}^{k}.
\label{eq:diversity}
\end{equation}
Here, $D_i^{k}$ is the minimum feature-space distance between candidate $\mathbf{v}_i$ and the retained subset $\mathcal{S}^{k}$. Taking the minimum penalizes a candidate whenever similar visual information has already been selected, so a larger $D_i^{k}$ indicates greater complementarity to the current subset. Unlike $R_i$, which remains fixed during subset construction, $D_i^{k}$ changes as $\mathcal{S}^{k}$ grows; its superscript $k$ denotes this dependence on the selection step. 

The diversity score requires at least one retained token and is therefore unavailable at initialization. We begin by selecting the visual token with the highest instruction relevance:
\begin{equation}
p
=
\underset{i=1,\ldots,N}{\mathrm{argmax}}\; R_i,
\qquad
\mathcal{S}^{1}
=
\{\mathbf{v}_p\}.
\label{eq:initialization}
\end{equation}
This first selection establishes a nonempty subset from which the diversity of the remaining candidates can be evaluated. Both $R_i$ and $D_i^{k}$ are computed solely from the hidden representations available at the pruning layer, without explicit attention-map extraction.

\subsection{Adaptive Relevance--Diversity Selection}
\label{sec:adaptive_selection}

With relevance and diversity defined, the remaining question is how to use them jointly when selecting the next visual token. The two criteria are complementary, but their relative importance need not remain fixed throughout subset construction. In particular, $R_i$ remains unchanged for a given pruning layer, whereas $D_i^k$ evolves as more visual information is retained. A fixed weighting would impose the same relevance--diversity trade-off despite this changing selection state. SIFT-VLA instead determines the relative emphasis of the two criteria from the current candidate set by measuring how much one criterion would be sacrificed when the other is optimized alone.

For the remaining candidates in $\mathcal{U}^k$, we first identify the tokens that individually maximize relevance and diversity:
\begin{equation}
\begin{aligned}
i_R^k
&=
\underset{i:\mathbf{v}_i\in\mathcal{U}^k}
{\mathrm{argmax}}\; R_i,
\\
i_D^k
&=
\underset{i:\mathbf{v}_i\in\mathcal{U}^k}
{\mathrm{argmax}}\; D_i^k.
\end{aligned}
\label{eq:reference_candidates}
\end{equation}
These two tokens represent the extreme choices obtained by considering either instruction relevance or subset diversity alone. Their cross-objective differences reveal how strongly the two criteria conflict under the current selection state. We define
\begin{equation}
\begin{aligned}
\Delta_R^k
&=
R_{i_R^k}
-
R_{i_D^k},
\\
\Delta_D^k
&=
D_{i_D^k}^{k}
-
D_{i_R^k}^{k}.
\end{aligned}
\label{eq:cross_objective_gap}
\end{equation}
Here, $\Delta_R^k$ measures the relevance lost when the diversity-maximizing candidate is preferred over the relevance-maximizing candidate, while $\Delta_D^k$ measures the corresponding diversity loss when relevance is optimized alone. A large $\Delta_R^k$ therefore indicates that disregarding relevance would be costly, whereas a large $\Delta_D^k$ indicates a greater cost of disregarding diversity.

We use these cross-objective gaps as state-dependent coefficients for the two criteria, assigning greater influence to the criterion that would incur a larger loss if neglected. For each remaining candidate, we define the joint selection score as

\begin{equation}
J_i^k
=
\Delta_R^k R_i
+
\Delta_D^k D_i^k,
\qquad
\mathbf{v}_i\in\mathcal{U}^k.
\label{eq:adaptive_score}
\end{equation}
The score in Eq.~\eqref{eq:adaptive_score} reflects the relevance--diversity trade-off observed in the current candidate set. A larger $\Delta_R^k$ makes instruction relevance contribute more strongly to the candidate ranking, whereas a larger $\Delta_D^k$ increases the influence of subset diversity. In this way, the relative contribution of the two criteria is adjusted according to the cost of neglecting either objective at the current selection step.

We select the candidate with the largest joint score and add it to the retained subset:
\begin{equation}
\begin{aligned}
i_{\mathrm{sel}}^k
&=
\underset{i:\mathbf{v}_i\in\mathcal{U}^k}
{\mathrm{argmax}}\; J_i^k,
\\
\mathcal{S}^{k+1}
&=
\mathcal{S}^{k}
\cup
\{\mathbf{v}_{i_{\mathrm{sel}}^k}\}.
\end{aligned}
\label{eq:adaptive_selection}
\end{equation}
Once the subset is updated, the diversity scores are recomputed with respect to $\mathcal{S}^{k+1}$. This changes the criterion-specific reference candidates and their cross-objective gaps for the next selection, allowing the relevance--diversity balance to adapt as the retained subset evolves. The process is repeated until $K$ visual tokens are retained, and the complete procedure is summarized in Algorithm~\ref{alg:SIFT-VLA}.

\input{algorithm}

%% file: algorithm.tex
\begin{algorithm}[t]
\caption{Overall Pipeline of SIFT-VLA}
\label{alg:SIFT-VLA}
\small
\begin{algorithmic}[1]
\setlength{\itemsep}{1.5pt} 

\Require Visual hidden states
$\mathcal{V}=\{\mathbf{v}_i\}_{i=1}^{N}$;
instruction hidden states
$\mathcal{T}=\{\mathbf{t}_j\}_{j=1}^{M}$;
number of retained visual tokens $K<N$

\Ensure Retained visual-token subset $\mathcal{S}^{K}$

\State $\mathbf{q}\gets
M^{-1}\sum_{j=1}^{M}\mathbf{t}_j$

\State Compute $R_i$ for $i=1,\ldots,N$
using Eq.~\eqref{eq:relevance}

\State $p\gets
\arg\max_{i=1,\ldots,N} R_i$

\State $\mathcal{S}^{1}\gets\{\mathbf{v}_p\}$,
$\quad
\mathcal{U}^{1}\gets
\mathcal{V}\setminus\mathcal{S}^{1}$

\For{$k=1,\ldots,K-1$}

    \State Compute $D_i^{k}$ for
    $\mathbf{v}_i\in\mathcal{U}^{k}$
    using Eq.~\eqref{eq:diversity}

    \State Compute $i_R^k$ and $i_D^k$
    using Eq.~\eqref{eq:reference_candidates}

    \State Compute $\Delta_R^k$ and $\Delta_D^k$
    using Eq.~\eqref{eq:cross_objective_gap}

    \If{$\Delta_R^k+\Delta_D^k=0$}

        \State $i_{\mathrm{sel}}^k
        \gets i_R^k$

    \Else

        \State Compute $J_i^k$ for
        $\mathbf{v}_i\in\mathcal{U}^{k}$
        using Eq.~\eqref{eq:adaptive_score}

        \State $i_{\mathrm{sel}}^k
        \gets
        \arg\max_{i:\mathbf{v}_i\in\mathcal{U}^{k}}
        J_i^k$

    \EndIf

    \State $\mathcal{S}^{k+1}
    \gets
    \mathcal{S}^{k}
    \cup
    \{\mathbf{v}_{i_{\mathrm{sel}}^k}\}$

    \State $\mathcal{U}^{k+1}
    \gets
    \mathcal{V}\setminus\mathcal{S}^{k+1}$

\EndFor

\State \Return $\mathcal{S}^{K}$
\end{algorithmic}
\end{algorithm}

%% file: 4_experiment.tex
\section{Experiments}
\begin{table*}[htbp]
\centering
\caption{LIBERO results with OpenVLA and $\pi_{0.5}$ across token-retention ratios. We report success rate, FLOPs, and latency. SIFT-VLA denotes our method. $^{\dagger}$ denotes FlashAttention.}
\label{tab:main result}
\resizebox{1\textwidth}{!}{%
\setlength{\tabcolsep}{3pt} 
\begin{tabular}{c|cccc|ccc|cccc|ccc}
\noalign{\hrule height 1.0pt}
\multirow{2}{*}{Method} & \multicolumn{7}{c|}{OpenVLA} & \multicolumn{7}{c}{$\pi_{0.5}$} \\
\cline{2-15}
 & Spatial & Object & Goal & Long & Avg.(\%)$\uparrow$ & FLOPs(T)$\downarrow$  & Latency(ms)$\downarrow$  & Spatial & Object & Goal & Long &Avg.(\%)$\uparrow$ & FLOPs(T)$\downarrow$  & Latency(ms)$\downarrow$  \\
\hline
Vanilla & 85.0 & 87.4 & 74.4 & 52.6 & 74.9 & 3.807 & 149.30
        & 98.8 & 99.0 & 97.6 & 93.0 & 97.1 & 3.975 & 31.87 \\
\hline
\multicolumn{15}{c}{\cellcolor[HTML]{EFEFEF}Retain 50\% Tokens} \\
\hline
SparseVLM~\cite{zhang2024sparsevlm} & 84.2 & 86.2 & 77.8 & 47.0 & 73.8 & 2.275 & 141.28 
& 97.6 & 98.6 & 96.0 & 91.8 & 96.0 & 3.077 & 27.86 \\

FastV~\cite{chen2024image} & 84.6 & 86.8 & 74.0 & 51.2 & 74.2 & 2.275 & 141.27 &
98.6 & 98.4 & 94.4 & 92.0 & 95.9 & 3.077 & 27.82 \\

DivPrune~\cite{alvar2025divprune} & 85.4 & 65.0 & \textbf{79.4} & \textbf{59.2} & 72.3 & 2.275& 143.85& 
97.8 & 97.4 & 96.4 & 92.2 & 96.0 & 3.078 &  37.43\\

VLA-Cache~\cite{xu2026vla} & 80.2 & 64.8 & 75.4 & 43.2 & 65.9 & 2.295  &157.33 &
92.4 & \textbf{98.8} & 96.0 & 91.8 & 94.8 & 3.099 & 32.80 \\

VLA-Pruner~\cite{liu2025vla} & 84.8 & 86.6 & 75.0 & 54.8 & 75.3 & 2.302 & 151.49 & 
98.6 & 98.4 & 97.6 & \textbf{94.2} & \textbf{97.2} & 3.077 & 40.66 \\

Efficient-VLA~\cite{yang2026efficientvla} & 82.4 & 67.0 & 72.6 & 49.4 & 67.9 & \textbf{2.210} & 140.51 & 
91.4 & 96.2 & 91.8 & 85.0 & 91.1 & 2.076 & 21.97 \\

TEAM-VLA~\cite{ye2026token} & 73.0 & 46.4 & 72.8 & 39.8 & 58.0 & 2.290 & 162.78 & 
81.4 & 82.4 & 91.4 & 62.2 & 79.4 &\textbf{1.838} & 25.08 \\

SIFT-VLA (Ours) & \textbf{86.0} & \textbf{87.2} & \textbf{79.4} & 53.0 & \textbf{76.4} & 2.277 & 139.85 & 
\textbf{98.8} & 98.2 & 97.0 & 90.2 & 96.1 & 2.195 &  20.22 \\

SIFT-VLA$^{\dagger}$ (Ours) & \textbf{86.0} & \textbf{87.2} & \textbf{79.4} & 53.0 & \textbf{76.4} & 2.277 & \textbf{138.65} & 
98.0 & 98.2 & \textbf{98.2} & 91.0 & 96.4 & 2.195 & \textbf{19.65} \\

\hline
\multicolumn{15}{c}{\cellcolor[HTML]{EFEFEF}Retain 25\% Tokens} \\
\hline
SparseVLM~\cite{zhang2024sparsevlm} & 79.0 & 71.8 & 70.6 & 36.8 & 64.6 & 1.515 & 134.01 & 
90.6 & 94.4 & 93.0 & 82.2 & 90.1 & 2.633 & 24.74 \\

FastV~\cite{chen2024image} & 79.6 & 77.6 & 70.8 & 35.6 & 65.9 & 1.517 & 134.00 & 
94.4 & 97.2 & 85.8 & 86.0 & 90.9 & 2.633 & 24.70 \\

DivPrune~\cite{alvar2025divprune} & 80.6 & 61.4 & 77.2 & 53.2 & 68.1 & 1.514 & 134.82 &
97.4 & 98.0 & 97.2 & \textbf{91.8} & 96.1 & 2.634 & 27.90 \\

VLA-Cache~\cite{xu2026vla} & 69.6 & 53.6 & 72.6 & 24.6 & 55.1 & 1.515 & 152.10 & 
88.4 & 93.8 & 84.6 & 85.0 & 88.0 & 2.661 & 29.73 \\

VLA-Pruner~\cite{liu2025vla} & 81.4 & 83.2 & 73.4 & 49.6 & 71.9 & 1.551 & 141.90 & 
97.4 & \textbf{99.4} & 95.8 & 91.2 & 96.0 & 2.633 & 31.80 \\

Efficient-VLA~\cite{yang2026efficientvla} & 73.4 & 54.6 & 66.6 & 36.6 & 57.8 & \textbf{1.463} & 134.20 & 
72.2 & 86.2 & 76.2 & 49.4 & 71.0 & 1.611 & 22.12 \\

TEAM-VLA~\cite{ye2026token} & 68.8 & 43.4 & 70.0 & 36.6 & 54.7 & 1.872 & 153.06 & 
35.6 & 81.8 & 69.0 & 45.2 & 57.9 &\textbf{1.316} & 21.72 \\

SIFT-VLA (Ours) & 85.0 & 83.0 & \textbf{78.2} & \textbf{58.8} & \textbf{76.3} & 1.518 & 132.66 & 
\textbf{98.4} & 97.8 & \textbf{98.0} & 91.4 & \textbf{96.4} & 1.760 & 17.93 \\

SIFT-VLA$^{\dagger}$ (Ours) & \textbf{85.8} & \textbf{85.0} & 78.0 & 52.8 & 75.4 & 1.518 & \textbf{130.68} & 97.4 & 97.8 & 97.2 & 91.0 & 95.9 & 1.760 & \textbf{17.41 }\\

\hline
\multicolumn{15}{c}{\cellcolor[HTML]{EFEFEF}Retain 12.5\% Tokens} \\
\hline
SparseVLM~\cite{zhang2024sparsevlm} & 65.8 & 71.8 & 54.4 & 15.8 & 52.0 & 1.138 & 132.00 & 
62.8 & 80.2 & 80.4 & 48.2 & 67.9 & 2.413 & 23.57  \\

FastV~\cite{chen2024image} & 59.6 & 34.2 & 52.4 & 14.0 & 40.1 & 1.142 & 131.79 & 
75.0 & 86.6 & 73.2 & 64.8 & 74.9 & 2.413 & 23.50\\

DivPrune~\cite{alvar2025divprune} & 66.0 & 63.0 & 63.0 & 33.4 & 56.4 & \textbf{1.140} & 133.58 & 
94.6 & 97.4 & 94.0 & 87.4 & 93.4 & 2.414 & 23.92 \\

VLA-Cache~\cite{xu2026vla} & 38.8 & 14.0 & 47.0 & 3.6 & 25.9 & 1.155 & 149.04 & 
70.0 & 71.2 & 72.8 & 69.2 & 70.8 & 2.442 &  28.47\\

VLA-Pruner~\cite{liu2025vla} & 73.6 & 70.2 & 63.2 & 34.6 & 60.4 & 1.179 & 139.49 & 
90.8 & 95.8 & 93.2 & 84.2 & 91.0 & 2.413 & 28.01 \\

Efficient-VLA~\cite{yang2026efficientvla} & 58.8 & 24.8 & 44.8 & 9.8 & 34.6 & 1.048 & 130.26 & 
38.6 & 40.0 & 45.6 & 15.0  & 34.8 & 1.381 & 21.94 \\

TEAM-VLA~\cite{ye2026token} & 63.0 & 39.8 & 65.8 & 33.8 & 50.6 & 1.668 & 152.01 & 
22.4 & 81.8 & 68.6 & 45.6 & 54.6 & \textbf{1.057} & 22.02 \\

SIFT-VLA (Ours) & \textbf{74.4} & \textbf{79.4} & \textbf{71.8} & 44.2 & \textbf{67.5} & 1.140 & 130.86 & 
96.0 & 97.6 & \textbf{97.0} & 87.2 & 94.5 & 1.544 & 16.55 \\

SIFT-VLA$^{\dagger}$ (Ours) & 73.0 & 79.2 & 69.0 & \textbf{45.0} & 66.6  & 1.140 & \textbf{128.36} & 
\textbf{96.4} & \textbf{97.8} & \textbf{97.0} & \textbf{87.6} & \textbf{94.7} & 1.544 & \textbf{16.29} \\

\noalign{\hrule height 1.0pt}
\end{tabular}
}
\end{table*}
\subsection{Experimental Setup}

\textbf{VLA Backbones.}
We evaluate SIFT-VLA on three VLA architectures with different action-generation mechanisms: OpenVLA~\cite{kim2024openvla}, $\pi_{0.5}$~\cite{intelligence2025pi05}, and CogACT~\cite{li2024cogact}. OpenVLA autoregressively predicts discrete action tokens, CogACT generates continuous action sequences using a diffusion-based action module, and $\pi_{0.5}$ generates continuous action chunks through a flow-matching action expert. SIFT-VLA applies the same visual-token selection rule to all three backbones while preserving their original action-generation mechanisms. For visual input, OpenVLA and CogACT use a single third-person camera view, yielding 256 visual tokens. For $\pi_{0.5}$ on LIBERO, we use both a third-person camera view and a wrist-mounted camera view, yielding a combined sequence of 512 visual tokens.

\textbf{Simulation Benchmarks.}
We evaluate OpenVLA and $\pi_{0.5}$ on LIBERO~\cite{liu2023libero}, and CogACT on SIMPLER~\cite{li2024evaluatingrealworldrobotmanipulation}. LIBERO consists of four task suites---Spatial, Object, Goal, and Long-Horizon---designed to evaluate different aspects of manipulation capability. Each suite contains 10 manipulation tasks, and we conduct 50 evaluation episodes for each task. OpenVLA and $\pi_{0.5}$ are evaluated at token-retention ratios of 50\%, 25\%, and 12.5\%. SIMPLER provides a simulation environment and robot setting distinct from LIBERO and evaluates the Google robot arm under two complementary settings, Visual Matching and Variant Aggregation, each containing four manipulation tasks. We use the official CogACT pretrained weights provided for SIMPLER and evaluate all pruning methods at 25\% token retention.

\textbf{Evaluation Protocol.}
For each backbone, the unpruned baseline and all pruning methods are evaluated using the same model checkpoint and visual-input configuration. In the main experiments, visual-token pruning is performed immediately before the third Transformer layer (index 2 under zero-based indexing), using the hidden states entering that layer. The first two layers process the full visual-token sequence, while the reduced sequence is processed from the third layer onward. We use this pruning location based on the pruning-layer ablation in Sec.~\ref{sec:ablation}.

We report success rate, FLOPs, and CUDA latency. Success rate measures task-level manipulation performance, FLOPs quantify theoretical computational cost, and CUDA latency measures GPU execution time. FLOPs are measured exclusively for the LLM backbone, and CUDA latency covers LLM processing and action generation for a single action prediction. Both metrics include token-selection overhead. SIFT-VLA$^{\dagger}$ denotes the same SIFT-VLA token-selection procedure with FlashAttention enabled in the VLA backbone. All experiments run on Linux using an NVIDIA RTX 4090 GPU, except for SIMPLER evaluations, which use an NVIDIA RTX A6000 GPU.

\subsection{Evaluation Results}

\begin{figure*}[t]
    \centering
    \includegraphics[width=1\linewidth]{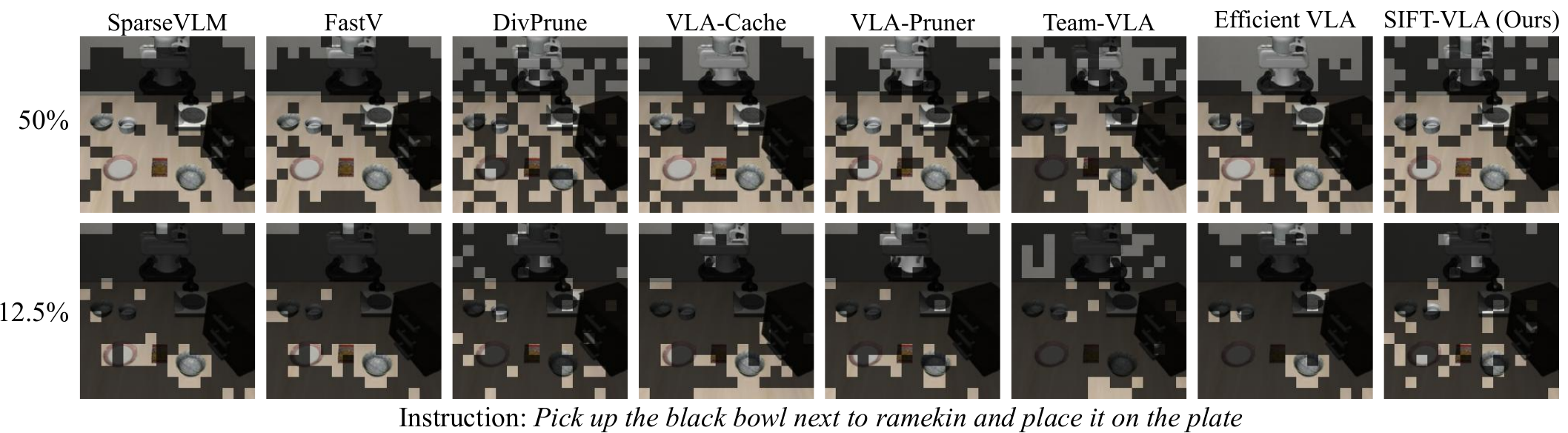}
    \caption{\textbf{Qualitative comparison of visual-token selection.}
    Retained visual-token locations at 50\% and 12.5\% retention. Darkened patches indicate pruned tokens. SIFT-VLA preserves instruction-relevant regions while maintaining complementary visual context, with the difference becoming more pronounced under aggressive token reduction.}
    \label{fig:visualization}
\end{figure*}

\textbf{Results on LIBERO.}
Table~\ref{tab:main result} compares SIFT-VLA with existing visual-token pruning methods on OpenVLA and $\pi_{0.5}$ across token-retention ratios of 50\%, 25\%, and 12.5\%. SIFT-VLA consistently achieves the highest average success rate on OpenVLA across all three retention ratios. More importantly, its advantage becomes increasingly apparent as the visual-token budget is reduced. While several competing methods degrade substantially under aggressive pruning, SIFT-VLA retains comparatively strong manipulation performance even when only 12.5\% of the original visual tokens are preserved. This trend indicates that jointly preserving instruction-relevant and complementary visual information becomes particularly important when the available token budget is highly constrained.

A similar pattern is observed with $\pi_{0.5}$. At 50\% retention, SIFT-VLA remains competitive with the strongest pruning baselines, while at 25\% and 12.5\% retention it achieves the highest average success rates among the compared methods. The stronger relative performance at lower retention ratios further supports the robustness of SIFT-VLA to aggressive visual-token reduction across different VLA architectures. In several OpenVLA settings, SIFT-VLA also matches or exceeds the performance of the unpruned model, consistent with prior observations that removing redundant or task-irrelevant visual information can occasionally benefit downstream prediction~\cite{chen2024image}.

The attention-map-free method of SIFT-VLA further allows token pruning to be combined with FlashAttention. SIFT-VLA$^{\dagger}$ in Table~\ref{tab:main result} denotes this configuration. Enabling FlashAttention provides substantial additional reductions in computational cost and inference latency, while largely preserving the manipulation performance of SIFT-VLA. Minor performance variations are observed across some settings despite the mathematically equivalent attention formulation, potentially reflecting numerical differences in reduced-precision fused execution. Nevertheless, SIFT-VLA$^{\dagger}$ remains highly competitive and retains particularly strong performance under aggressive pruning. These results highlight an important advantage of the proposed formulation: task-aware visual-token reduction can be combined with attention execution to improve inference efficiency without incurring the severe performance degradation observed in several aggressively pruned baselines.

\begin{table}[t]
\caption{SIMPLER results with CogACT under Visual Matching and Variant Aggregation at 25\% token retention.}
\centering
\label{tab:simpler result}
\resizebox{0.49\textwidth}{!}{%
\setlength{\tabcolsep}{2.5pt} 
\begin{tabular}{c|cccc|ccc}
\noalign{\hrule height 1.0pt}
\multirow{2}{*}{Method} &
\multirow{2}{*}{Pick} &
\multirow{2}{*}{Move} &
\multirow{2}{*}{Drawer} &
\multirow{2}{*}{Apple} &
Avg. &
FLOPs &
Latency \\ 
& & & & & (\%)$\uparrow$  & (T)$\downarrow$ & (ms)$\downarrow$ \\
\hline
\multicolumn{8}{c}{Visual Matching} \\
\hline
Vanilla~\cite{li2024cogact}
& 93.0 & 80.4 & 71.8 & 39.8 & 71.2 & 3.614 & 76.44 \\
\hline
FastV~\cite{chen2024image}
& \textbf{94.7} & 80.4 & 71.3 & 25.0 & 67.9 & 1.427 & 61.39 \\
VLA-Pruner~\cite{liu2025vla}
& 86.3 & 82.1 & \textbf{76.9} & 42.6 & 72.0 & 2.491 & 107.42 \\
SIFT-VLA (Ours)
& 90.7 & \textbf{82.5} & 73.6 & 48.1 & 73.7 & \textbf{1.345} & 60.54 \\
SIFT-VLA$^{\dagger}$ (Ours)& 92.0 & 82.1 & 75.5& \textbf{49.1}  &\textbf{74.7}  & \textbf{1.345} & \textbf{59.82} \\
\hline
\multicolumn{8}{c}{Variant Aggregation} \\
\hline
CogACT~\cite{li2024cogact}
& 89.9 & 77.8 & 26.7 & 46.6 & 60.3 & 3.614 & 76.51 \\
\hline
FastV~\cite{chen2024image}
& \textbf{90.2} & \textbf{72.7} & 28.0 & 39.2 & 57.5 & 1.427 & 61.32 \\
VLA-Pruner~\cite{liu2025vla}
& 85.8 & 69.8 & \textbf{36.2} & 37.0 & 57.2 & 2.491 & 107.98 \\
SIFT-VLA (Ours)
& 89.1 & 70.5 & 28.8 & 52.4 & 60.2 & \textbf{1.345} & 60.44 \\
SIFT-VLA$^{\dagger}$ (Ours) & 87.8 & 71.5 & 30.4 & \textbf{54.0} & \textbf{60.9} & \textbf{1.345} & \textbf{59.75}  \\
\noalign{\hrule height 1.0pt}
\end{tabular}
}
\end{table}

\textbf{Qualitative Analysis.}
Fig.~\ref{fig:visualization} provides further insight into the token-selection behavior of different pruning methods. At 50\% retention, many methods preserve sufficient visual coverage and their differences are relatively limited. The distinction becomes clearer at 12.5\% retention, where the small token budget forces each method to prioritize a much more selective visual subset. SIFT-VLA retains visual evidence associated with the manipulated object and gripper while also preserving complementary surrounding context. This behavior reflects the two components of the proposed criterion: instruction relevance focuses the retained subset on task-related evidence, while subset-dependent diversity discourages repeatedly selecting visually redundant regions. The qualitative patterns are consistent with the stronger robustness of SIFT-VLA observed under aggressive pruning in Table~\ref{tab:main result}.

\begin{table}[t]
\centering
\caption{Ablation of relevance--diversity selection on LIBERO at 25\% and 12.5\% token retention. Average success rates (\%) are reported.}
\label{tab:selection_ablation}
\begin{tabular}{c|cc|cc}
\noalign{\hrule height 1.0pt}
\multirow{2}{*}{Selection Rule}
& \multicolumn{2}{c|}{Retain 25\% Tokens}
& \multicolumn{2}{c}{Retain 12.5\% Tokens} \\
\cline{2-5}
& OpenVLA & $\pi_{0.5}$ & OpenVLA & $\pi_{0.5}$ \\
\hline
Relevance Only (R)
& 17.8 & 83.4 & 1.3 & 42.0 \\
$0.7R + 0.3D$
& 68.2 & 95.4 & 50.5 & 82.2 \\
$0.5R + 0.5D$
& 74.0 & 96.1 & 67.3 & 92.8 \\
$0.3R + 0.7D$
& 74.8 & 96.0 & 65.3 & 94.2 \\
Diversity Only (D)
& 73.7 & 96.3 & 57.4 & 93.8 \\
SIFT-VLA
& \textbf{76.3} & \textbf{96.4} & \textbf{67.5} & \textbf{94.5} \\
\noalign{\hrule height 1.0pt}
\end{tabular}
\end{table}

\textbf{Results on SIMPLER.}
Table~\ref{tab:simpler result} evaluates SIFT-VLA with CogACT under the Visual Matching and Variant Aggregation settings of SIMPLER. SIFT-VLA achieves the highest average success rate among the evaluated inference-acceleration methods in both settings while also reducing FLOPs and inference latency. These results are particularly important because CogACT differs substantially from the OpenVLA and $\pi_{0.5}$ backbones evaluated on LIBERO: OpenVLA autoregressively predicts discrete actions, $\pi_{0.5}$ uses a flow-matching action expert, and CogACT employs diffusion-based continuous action generation. The consistent effectiveness of the same SIFT-VLA selection rule across these architectures indicates that its hidden-state relevance--diversity criterion is not tied to a particular VLA backbone or action-generation mechanism.

\subsection{Ablation Studies}
\label{sec:ablation}

\textbf{Relevance--Diversity Selection.}
SIFT-VLA selects visual tokens by jointly considering instruction relevance
and subset-dependent feature diversity. We examine whether both criteria are
necessary and, more importantly, whether their relative contribution can be
captured by a fixed combination throughout token selection. To this end, we
compare relevance-only and diversity-only selection, three fixed
relevance--diversity combinations, and the full SIFT-VLA selection rule on
OpenVLA and $\pi_{0.5}$. We focus on 25\% and 12.5\% token retention, where
only a small visual subset can be preserved and the choice of retained tokens
therefore has a greater influence on manipulation performance. For all
variants involving diversity, the subset-dependent diversity score is updated
after every selection step.

Table~\ref{tab:selection_ablation} shows that the two criteria play
complementary roles in constructing the retained subset. Relevance-only
selection deteriorates sharply under constrained token budgets,
particularly on OpenVLA, indicating that instruction alignment alone does
not sufficiently prevent redundant visual evidence from occupying the
limited budget. Diversity-only selection is more robust, but is not
consistently optimal because it does not explicitly favor instruction-relevant
visual evidence. Combining the two criteria substantially improves
performance; however, the best fixed combination varies across backbones
and retention settings. A diversity-heavy combination performs best among
the fixed rules for OpenVLA at 25\% retention and $\pi_{0.5}$ at 12.5\%,
whereas equal weighting is preferred in the other two cases. This variation
shows that a single fixed relevance--diversity balance is not equally
effective across inference conditions, whereas SIFT-VLA achieves the
highest success rate in all four settings.

\textbf{Pruning Layer.}
The pruning location determines both the quality of the hidden representations
used for token selection and the amount of computation that can be removed
after pruning. Applying SIFT-VLA at an earlier layer reduces the cost of more
subsequent Transformer layers, whereas pruning at a later layer uses deeper
representations at the expense of smaller computational savings. We therefore
evaluate SIFT-VLA at four pruning locations using OpenVLA on LIBERO with
25\% token retention, removing visual tokens immediately before the
$\ell$-th Transformer layer for $\ell \in \{1,2,3,4\}$.

\begin{table}[t]
\centering
\caption{Pruning-layer ablation for SIFT-VLA with OpenVLA on LIBERO at 25\% token retention. }
\label{tab:layer_ablation}
\resizebox{0.49\textwidth}{!}{%
\setlength{\tabcolsep}{2pt} 
\begin{tabular}{c|cccc|ccc}
\noalign{\hrule height 1.0pt}
Laye($\ell$) & Spatial & Object & Goal & Long & Avg.(\%) & FLOPs(T) & Latency(ms) \\
\hline
1 & 80.0 & 80.2 & 79.0 & 53.8 & 73.3 & \textbf{1.360} & \textbf{131.41}\\
2 & 80.0 & \textbf{85.4} & 77.6 & 55.4 & 74.6 & 1.439 & 134.71 \\
3 & \textbf{85.0} & 83.0 & 78.2 & \textbf{58.8} & \textbf{76.3} & 1.518 & 132.66 \\
4 & 83.8 & 85.0 & \textbf{79.2} & 53.2 & 75.3 & 1.587 & 135.02 \\
\noalign{\hrule height 1.0pt}
\end{tabular}
}
\end{table}

As shown in Table~\ref{tab:layer_ablation}, pruning before the first or
second Transformer layer provides greater computational savings but results
in lower average success rates. Moving the pruning point to the third layer
improves manipulation performance while retaining substantial reductions in
FLOPs and latency. Delaying pruning further to the fourth layer increases
computational cost without providing an additional performance benefit.
These results indicate that the third layer provides the most favorable
performance--efficiency trade-off among the evaluated pruning locations.
We therefore use the third Transformer layer as the default pruning point
in all main experiments.

\textbf{Multi-View Token Allocation.}
Unlike OpenVLA, $\pi_{0.5}$ receives visual observations from both a
third-person camera and a wrist-mounted camera, introducing an additional
choice of how the retained-token budget should be distributed across views.
We compare two strategies under the same total token budget.
\textit{Per-View} selection assigns a fixed token budget to each camera view,
applies SIFT-VLA independently within each view, and then concatenates the
retained tokens. In contrast, \textit{Global} selection first combines the
visual tokens from both views into a single candidate pool and applies
SIFT-VLA once under a shared total token budget. We evaluate both strategies
at 50\%, 25\%, and 12.5\% token retention.

\begin{table}[t]
\centering
\caption{Ablation of multi-view token allocation for SIFT-VLA with $\pi_{0.5}$ on LIBERO.}
\label{tab:view_ablation}
\small
\resizebox{0.48\textwidth}{!}{%
\begin{adjustbox}{max width=\columnwidth}
\begin{tabular}{c|cccc|c}
\noalign{\hrule height 1.0pt}
Selection Strategy & Spatial & Object & Goal & Long & Avg.(\%) \\
\hline
\multicolumn{6}{c}{\cellcolor[HTML]{EFEFEF}Retain 50\% Tokens} \\
Per-View & 98.6 & 98.8 & 97.6 & 92.2 & 96.8 \\
Global   & 98.8 & 99.0 & 97.6 & 92.8 & 97.1 \\
\hline
\multicolumn{6}{c}{\cellcolor[HTML]{EFEFEF}Retain 25\% Tokens} \\
Per-View & 97.6 & 98.8 & 98.2 & 88.4 & 95.8 \\
Global    & 98.4 & 97.8 & 98.0 & 91.4 & 96.4 \\
\hline
\multicolumn{6}{c}{\cellcolor[HTML]{EFEFEF}Retain 12.5\% Tokens} \\
Per-View & 94.8 & 96.6 & 97.0 & 87.8 & 94.1 \\
Global   & 96.4 & 97.8 & 97.0 & 87.6& 94.7\\
\noalign{\hrule height 1.0pt}
\end{tabular}
\end{adjustbox}
}
\end{table}

As shown in Table~\ref{tab:view_ablation}, Joint selection consistently
outperforms Per-View selection across the evaluated retention ratios.
Assigning a fixed budget to each view constrains token selection within
predefined camera boundaries, even when the visual evidence useful for the
current instruction is distributed unevenly across the two views. Joint
selection removes this constraint and allows tokens from both cameras to
compete directly according to the SIFT-VLA criterion. Instruction relevance
can therefore prioritize useful evidence regardless of its source view,
while subset-dependent diversity discourages redundant selections across
the combined multi-view representation and promotes complementary visual
evidence.

\begin{table}[t]
\centering
\caption{Execution time of SIFT-VLA using $\pi_{0.5}$, with FlashAttention enabled or disabled.}
\label{tab:cumulative_latency}
\resizebox{0.48\textwidth}{!}{%
\begin{tabular}{c|cccc|c}
\noalign{\hrule height 1.0pt}
Method & Spatial & Object & Goal & Long & Time(s)$\downarrow$ \\
\hline
\multicolumn{6}{c}{\cellcolor[HTML]{EFEFEF}Retain 50\% Tokens} \\
SIFT-VLA (Ours)              & 2.68 & 3.50 & 2.74 & 6.81 & 3.93 \\
SIFT-VLA$^{\dagger}$ (Ours)  & 2.31 & 3.09 & 2.86 & 5.86 & 3.53 \\
\hline
\multicolumn{6}{c}{\cellcolor[HTML]{EFEFEF}Retain 25\% Tokens} \\
SIFT-VLA (Ours)              & 2.67 & 3.48 & 2.68 & 6.27 & 3.77 \\
SIFT-VLA$^{\dagger}$ (Ours)  & 2.26 & 3.09 & 2.37 & 5.35 & 3.27 \\
\hline
\multicolumn{6}{c}{\cellcolor[HTML]{EFEFEF}Retain 12.5\% Tokens} \\
SIFT-VLA (Ours)              & 2.62 & 3.42 & 2.41 & 6.11 & 3.64 \\
SIFT-VLA$^{\dagger}$ (Ours)  & 2.24 & 3.05 & 2.32 & 5.31 & 3.23 \\
\noalign{\hrule height 1.0pt}
\end{tabular}
}
\end{table}

\textbf{Cumulative Inference Execution Time.}
Table~\ref{tab:cumulative_latency} compares the cumulative inference execution time of SIFT-VLA using $\pi_{0.5}$ on LIBERO, with FlashAttention enabled or disabled under otherwise identical settings. Unlike the CUDA measurements for single prediction in the main comparisons, this ablation measures the cumulative execution time of the full end-to-end action prediction pipeline. Within each task, we sum the execution times of all action prediction steps until episode completion and average the episode totals over matched episodes that both variants successfully complete from the same initial conditions. These task-level means are then averaged within each suite, and the overall mean is computed across the four suites.

Enabling FlashAttention reduces cumulative inference execution time
across the evaluated token-retention ratios, demonstrating an additional speed benefit beyond visual-token pruning alone. The attention-map-free architecture of SIFT-VLA enables FlashAttention in VLAs without changing the relevance–diversity token-selection procedure. This compatibility allows faster attention execution to complement token pruning, with time savings accumulating over repeated action predictions. For real-robot deployment, shorter end-to-end inference times could reduce waiting between observations and action updates, potentially shortening overall task-completion times. 

%% file: 5_conclusion.tex
\section{Conclusion}
We presented SIFT-VLA, a training-free visual-token pruning framework for task-aware VLA inference without explicit attention-map extraction. SIFT-VLA estimates instruction relevance directly from visual--language hidden representations and complements it with subset-dependent feature diversity, preserving task-relevant evidence while reducing redundant visual information. Experiments across multiple VLA architectures and simulation benchmarks demonstrate that SIFT-VLA maintains strong manipulation performance under aggressive token reduction while reducing LLM-backbone latency. By operating entirely on hidden representations, SIFT-VLA further enables visual-token pruning to be combined with fused FlashAttention execution, demonstrating that task-aware token reduction and efficient attention computation can be jointly exploited for VLA inference. Real-robot execution of SIFT-VLA is shown in the accompanying video.